\documentclass{midl}
\jmlrproceedings{}{}

\usepackage{booktabs}

\usepackage{float}
\usepackage{multirow}
\usepackage{xcolor}
\usepackage{longtable}

\title[Cross-Modal Interaction in Multimodal Deep Learning]{Understanding Cross-Modal Interaction in Multimodal Deep Learning: A Study in PET/CT Segmentation}

\midlauthor{
\Name{Mohamed Mahmoud\midljointauthortext{Contributed equally}\nametag{$^{1,5,6}$}}
\Email{mohamed.mahmoud2@ucalgary.ca}
\AND
\Name{Ahmed Osman\midlotherjointauthor\nametag{$^{2,4}$}}
\Email{ahmed.osman2@ucalgary.ca}
\AND
\Name{Mohamed Abdelgawad\midlotherjointauthor\nametag{$^{3}$}}
\Email{mohamed.nasser.abdelgawad@fau.de}
\AND
\Name{Omar Boursalie\nametag{$^{2,4}$}}
\Email{omar.boursalie@ucalgary.ca}
\AND
\Name{Sangjune Laurence Lee\nametag{$^{6,\ddagger}$}}
\Email{sangjune.lee@ucalgary.ca}
\AND
\Name{Roberto Souza\nametag{$^{1,5,\ddagger}$}}
\Email{roberto.souza2@ucalgary.ca}
\\
\addr $^{1}$ Department of Electrical and Computer Engineering, University of Calgary, Calgary, AB, Canada\\
\addr $^{2}$ Department of Biomedical Engineering, University of Calgary, Calgary, AB, Canada\\
\addr $^{3}$ Medical Engineering, Friedrich-Alexander-Universit\"{a}t Erlangen-N\"{u}rnberg (FAU), Erlangen, Germany\\
\addr $^{4}$ Centre for Health Informatics, University of Calgary, Calgary, AB, Canada\\
\addr $^{5}$ Hotchkiss Brain Institute, University of Calgary, Calgary, AB, Canada\\
\addr $^{6}$ Arthur J.E. Child Comprehensive Cancer Centre, Cancer Care Alberta, Calgary, Alberta, Canada
\addr $^{\ddagger}$ Co-senior authors
}

\begin{document}

\maketitle

\begin{abstract}
Multimodal models can improve by combining modalities, but this does not necessarily mean they learn cross-modal interactions: gains may instead come from adding independent, modality-specific evidence. Although this distinction has been studied in vision-language tasks, it remains underexplored in medical imaging, where multimodal fusion is widely used for dense prediction. We adapt Empirical Multimodally-Additive function Projection (EMAP) to lesion segmentation by projecting per-pixel logits onto the closest additive approximation; the performance lost after projection measures a model's reliance on cross-modal interaction. We study positron emission tomography (PET) and computed tomography (CT), which provide metabolic and anatomical information, respectively, using two public whole-body cohorts: prostate-specific membrane antigen (PSMA) scans from patients with prostate cancer and fluorodeoxyglucose (FDG) scans from patients with diverse malignancies. We evaluate U-Net and Vision Transformer (ViT) models with late, intermediate, and early fusion, as well as Mirror U-Net. Early-fusion U-Nets improve Dice over PET alone by 11.4 percentage points on PSMA and 24.0 on FDG. However, about two-thirds of the PSMA gain, compared with one-fifth of the FDG gain, is lost under the additive projection. Mirror U-Net behaves like a PET-only model at inference, while ViTs gain at most 2.2 points from CT and their additive approximations can perform below the PET-only baseline. These findings show that greater fusion complexity does not necessarily yield greater reliance on cross-modal interaction. We recommend evaluating multimodal models against their additive approximations alongside standard accuracy metrics.
\end{abstract}

\section{Introduction}
\label{sec:introduction}

In medical imaging, clinical decisions often rest on several co-registered scans, such as positron emission tomography (PET) and computed tomography (CT), which are routinely acquired together as PET/CT. PET shows metabolic activity through radiotracers such as Fluorine-18 fluorodeoxyglucose ($^{18}$F-FDG), which reflects glucose metabolism across many cancers~\cite{BenHaim2009cs}, or prostate-specific membrane antigen (PSMA) ligands, which target prostate cancer cells, while CT, acquired in the same session, shows the anatomy~\cite{Blodgett2007kj}. Neither is reliable on its own for lesion segmentation: high tracer uptake also occurs in healthy organs and at sites of inflammation, producing false positives~\cite{Long2011wz,Rosenbaum2006bl}, whereas CT often misses small lymph node metastases and subtle lesions~\cite{Alsibani2024xm}. Fusion is expected to help because each modality can correct the other, and the most useful corrections are likely to depend on both scans at once, for example when the meaning of an uptake value depends on the tissue that CT shows at the same location. In clinical settings, additional modalities can increase acquisition time, contrast use where applicable, preprocessing burden, and vulnerability to missing data. It is therefore important to establish whether additional modalities provide complementary information, require complex fusion, or offer limited practical benefit.

Multimodal deep learning models increasingly combine several modalities, from images and text in vision--language models such as Contrastive Language--Image Pre-training (CLIP)~\cite{radford2021} to the co-registered scans of medical imaging. The usual motivation is that different modalities carry complementary information and that a jointly trained model learns how to combine them. Most multimodal research has therefore focused on architecture, building better fusion modules and alignment objectives~\cite{liang2023foundationstrendsmultimodalmachine}, while far fewer studies ask what joint training actually captures~\cite{9156420,liang2023quantifyingmodelingmultimodal}. Combining modalities does not guarantee improvement: jointly trained models can overfit as modalities converge at different rates~\cite{9156420}, and modalities compete during training so that only some are learned well~\cite{huang22e,abouyoussef2026}. Even when fusion helps, the gain may not come from the modalities working together: strong multimodal models have been shown to perform almost as well when replaced by their closest additive approximation, a sum of separate contributions from each modality~\cite{hessellee2020multimodal}, and learning non-additive interactions has required dedicated training objectives~\cite{wortweinetal2022beyond,colomboetal2021improving}. The basic question for any multimodal model is therefore whether the model learns cross-modal interaction or mostly adds up evidence from each modality, and overall accuracy alone cannot answer that question. PET/CT lesion segmentation is a natural testbed for studying cross-modal interaction, because useful PET/CT fusion can be expected to rely on interaction, and the extent of that reliance can be measured.

Fusion designs are typically compared by segmentation accuracy alone, on the implicit assumption that end-to-end training captures interactions between modalities. In PET/CT segmentation, the modalities are combined early by concatenating the input volumes~\cite{diagnostics13223481}, at intermediate layers through attention or gating~\cite{9354983,8737963}, or late by combining the outputs of separate networks~\cite{Zhou2023MedicalFusion}, and entries to the autoPET~\cite{Dexl481} and Head and Neck Tumor Segmentation (HECKTOR)~\cite{ANDREARCZYK2023102972} challenges have moved towards increasingly complex designs, such as the multi-task Mirror U-Net~\cite{Marinov}, without testing whether these designs capture interactions between metabolic uptake and anatomy. Empirical Multimodally-Additive function Projection (EMAP)~\cite{hessellee2020multimodal} measures how much of a model's performance survives when the model is replaced by its closest additive approximation, and information-theoretic measures separate redundant, unique, and synergistic information~\cite{liang2023quantifyingmodelingmultimodal}. Both analyses, however, were developed for tasks with a single prediction per sample, such as classification, and have not been applied to dense segmentation. It is therefore unknown whether PET/CT segmentation networks actually use the two modalities together, and how much of their benefit from CT comes from cross-modal interaction.

We test whether PET/CT segmentation networks rely on cross-modal interaction by adapting EMAP to dense segmentation: the per-pixel logits of each trained network are projected onto their closest additive approximation, and the Dice lost under this projection measures how much the network relies on interaction. Our contributions are:
\begin{itemize}
  \item We adapt EMAP to dense segmentation by projecting per-pixel logits, and measure each model's Dice gain over a PET-only model before and after projection.
  \item We apply this analysis to U-Net~\cite{ronneberger2015unetconvolutionalnetworksbiomedical} and Vision Transformer (ViT)~\cite{Dosovitskiy2021ViT} models with late, intermediate, and early fusion, and to Mirror U-Net~\cite{Marinov}, on two public whole-body PET/CT cohorts imaged with PSMA~\cite{Jeblick2024psmaTCIA} and FDG~\cite{Gatidis2022fdgTCIA}, separating how much CT adds to PET from how much of that gain requires cross-modal interaction.
  \item We find that CT improves U-Net segmentation over PET alone by up to $11.4$ percentage points on PSMA and $24.0$ on FDG, that the share of this gain requiring interaction differs strongly between the two tracers (about two-thirds on PSMA versus one-fifth on FDG), and that more complex designs do not make better use of CT: Mirror U-Net shows little reliance on interaction, and the ViTs gain at most $2.2$ points from CT while the additive approximations of their intermediate- and early-fusion models fall below PET alone.
  \item Based on these findings, we recommend evaluating multimodal models against their additive approximation alongside standard accuracy metrics.
\end{itemize}

The rest of the paper is organized as follows. Section~\ref{sec:RelatedWork} reviews multimodal fusion and interaction analysis, Section~\ref{sec:methodology} describes the additive projection for segmentation, Section~\ref{sec:experiments} presents the experimental setup, results, and discussion, and Section~\ref{sec:conclusion} summarizes our main findings; implementation details and additional ablations are given in the Appendix.

\section{Related Work}
\label{sec:RelatedWork}

PET/CT segmentation treats fusion as an architectural design problem and judges each design by its segmentation accuracy. Input-level fusion, where co-registered PET and CT are stacked as channels of a single U-Net-style network~\cite{ronneberger2015unetconvolutionalnetworksbiomedical}, remains a strong and widely used baseline~\cite{diagnostics13223481}. Feature-level designs instead encode the modalities separately and merge them inside the network, for example by letting PET produce spatial attention maps for CT features~\cite{9354983}, by learning spatially varying fusion weights~\cite{8737963}, or by using PET features to query anatomical CT representations~\cite{Ahmad2025sm}. Decision-level fusion instead combines the outputs of modality-specific networks~\cite{Zhou2023MedicalFusion}. Benchmark challenges such as autoPET~\cite{Dexl481} and HECKTOR~\cite{ANDREARCZYK2023102972} have encouraged increasingly elaborate variants, including multi-task designs such as Mirror U-Net, which splits and recombines modality-specific streams through auxiliary tasks~\cite{Marinov}. Because each design is judged by its Dice, these comparisons cannot tell whether a gain comes from the network combining metabolic and anatomical information or simply from processing each modality better on its own.

Work outside medical imaging has studied how multimodal models learn~\cite{liang2023foundationstrendsmultimodalmachine}. Alignment-based models such as CLIP~\cite{radford2021} learn a shared embedding space for images and text. Such models work well for retrieval and classification but do not address dense prediction, where co-registered images must be fused at every pixel. Jointly trained multimodal networks can underperform their best unimodal counterpart because the modalities overfit and converge at different rates~\cite{9156420}. Modalities can also compete during training, so that only some of them are learned well~\cite{huang22e}. These studies explain when fusion fails, mainly in classification. They do not show what a fusion model that does beat its unimodal counterparts has actually learned.

EMAP~\cite{hessellee2020multimodal} tests what a trained multimodal model relies on by replacing it with its closest additive approximation, a sum of separate contributions from each modality, and measuring how much performance is lost. On several image--text classification tasks, strong models lost little, which suggests that they rarely relied on interaction. Information-theoretic analyses instead decompose the information that the modalities provide about the label into redundant, unique, and synergistic parts~\cite{liang2023quantifyingmodelingmultimodal}. Other work proposes training objectives that encourage non-additive interactions or dependence between modalities~\cite{wortweinetal2022beyond,colomboetal2021improving}. All of these methods were developed for tasks with a single prediction per sample, such as classification or regression. Clinical multimodal segmentation models, in turn, are built on the assumption that joint training captures interactions between modalities. Because no interaction measure has been adapted to per-pixel prediction, this assumption is checked only indirectly through accuracy.

\section{Methodology}
\label{sec:methodology}

We measure how much a trained fusion network relies on cross-modal interaction rather than on separate contributions from each modality. We write the method for two generic modalities $A$ and $B$; in our experiments, $A$ is PET and $B$ is CT.

\paragraph{Additive models and cross-modal interaction.}
A fusion network $f$ maps co-registered inputs $a$ and $b$, here a PET and a CT slice of the same patient and position, to per-pixel logits $f(a, b) \in \mathbb{R}^{H \times W}$, which are thresholded at zero to give a lesion mask. Fusion designs differ only in where inside $f$ the two inputs are combined, from concatenating them at the input (early fusion) to averaging the logits of two separate networks (late fusion). We call $f$ \emph{multimodally additive} if $f(a, b) = g(a) + h(b)$ for some functions $g$ and $h$: each may be a deep, non-linear network, but each sees only one modality, so their evidence is simply added at every pixel. Late fusion is additive by construction. Anything beyond this is \emph{cross-modal interaction}, where the effect of one input depends on the other; for example, an additive model can lower its score wherever CT shows a particular organ, but it cannot make the effect of an uptake value depend on the tissue that CT shows at the same location.

\paragraph{Additive projection (EMAP).}
EMAP~\cite{hessellee2020multimodal} replaces a trained network with its closest additive function and measures the performance lost. Given $N$ sampled validation slices $\{(a_i, b_i)\}_{i=1}^{N}$, it evaluates the network on all $N^2$ combinations of an $A$ input with a $B$ input and computes, for each slice $i$,
\begin{equation}
\hat{f}(a_i, b_i) = \mathbb{E}_{j}\big[f(a_i, b_j)\big] + \mathbb{E}_{j}\big[f(a_j, b_i)\big] - \mathbb{E}_{j,l}\big[f(a_j, b_l)\big],
\label{eq:emap}
\end{equation}
where $\mathbb{E}_{j}$ averages over the $N$ slices. The first term fixes $a_i$ and averages over many $B$ partners, isolating the contribution of $a_i$; the second does the same for $b_i$; the third removes the overall mean, which would otherwise be counted twice. Partners therefore come from other slices by design: a modality's own contribution is measured by combining it with many partners drawn independently of it. For an additive $f$, Eq.~\eqref{eq:emap} recovers $f$ exactly; otherwise, $\hat{f}$ is the closest additive function in squared error over the sampled pairs, as shown by \citet[Appendix~A]{hessellee2020multimodal}. The performance lost under the projection measures how much the network relies on interaction.

\paragraph{Adapting EMAP to dense segmentation.}
Because the projection decouples across output dimensions, we apply Eq.~\eqref{eq:emap} independently at every pixel, so each slice yields an $H \times W$ map of projected logits. We project raw logits and threshold afterwards ($\hat{f} > 0$), since a function that is additive in logits is no longer additive after the sigmoid. As the sampled slices come from different patients and body positions, most combinations pair, for example, a thoracic PET slice with a pelvic CT slice; this is inherent to EMAP, which evaluates combinations that never occur in the data~\cite{hessellee2020multimodal}; an anatomy-matched control gives nearly identical results (Appendix C). Late-fusion models must be recovered exactly, which checks the implementation. Since evaluating all combinations requires $N^2$ forward passes per subsample, we follow \citet{hessellee2020multimodal}, who average over 15 random subsamples of 500 instances, and draw $k=3$ subsamples of $N=500$ slices (Algorithm~\ref{alg:emap}).

\begin{algorithm2e}[t]
\SetAlgoVlined
\SetAlgoSkip{smallskip}
\SetAlgoInsideSkip{0pt}
\SetInd{0.4em}{0.8em}
\SetNlSkip{0.5em}
\SetAlCapSkip{2pt}
\footnotesize
\caption{EMAP for dense prediction with repeated random subsamples (adapted from \citet{hessellee2020multimodal}). The network is evaluated on all $N^2$ combinations of the $N$ sampled slices; running sums are accumulated on the fly, so these $N^2$ logit maps (each of size $H \times W$) are never stored. All operations on maps are pixel-wise; other metrics are computed in the same way as Dice.}
\label{alg:emap}
\KwIn{trained network $f$; validation set $\mathcal{D}=\{(a_i, b_i, y_i)\}$ of co-registered slices from modalities $A$ and $B$ with label maps $y_i$; number of sampled slices $N$; number of repeats $k$}
\KwOut{segmentation metrics of the full model and of its additive projection, averaged over $k$ repeats}
\For{$r \leftarrow 1$ \KwTo $k$}{
  Draw $N$ slices from $\mathcal{D}$ uniformly at random without replacement\;
  $R_i \leftarrow \mathbf{0},\ C_i \leftarrow \mathbf{0}$ for $i = 1,\dots,N$;\ $S \leftarrow \mathbf{0}$ \tcp*{$H \times W$ logit maps}
  \For{$i \leftarrow 1$ \KwTo $N$}{
    \For{$j \leftarrow 1$ \KwTo $N$}{
      $z \leftarrow f(a_i, b_j)$ \tcp*{$A$ from slice $i$, $B$ from slice $j$}
      $R_i \leftarrow R_i + z$;\ $C_j \leftarrow C_j + z$;\ $S \leftarrow S + z$\;
      \lIf{$i = j$}{$z_i^{\mathrm{full}} \leftarrow z$}
    }
  }
  \For{$i \leftarrow 1$ \KwTo $N$}{
    $\hat{z}_i \leftarrow R_i/N + C_i/N - S/N^2$ \tcp*{additive projection}
    $\hat{y}_i \leftarrow \mathbb{I}[\hat{z}_i > 0]$;\ $y_i^{\mathrm{full}} \leftarrow \mathbb{I}[z_i^{\mathrm{full}} > 0]$ \tcp*{threshold each pixel}
  }
  $D_r^{\mathrm{full}} \leftarrow \frac{1}{N}\sum_i \mathrm{Dice}(y_i^{\mathrm{full}}, y_i)$;\ $D_r^{\mathrm{EMAP}} \leftarrow \frac{1}{N}\sum_i \mathrm{Dice}(\hat{y}_i, y_i)$\;
}
\Return{$\frac{1}{k}\sum_r D_r^{\mathrm{full}}$,\ $\frac{1}{k}\sum_r D_r^{\mathrm{EMAP}}$}
\end{algorithm2e}

\section{Evaluation}
\label{sec:experiments}

\begin{table}[t]
\centering
\newcommand{\tabsd}[1]{\,{\color{gray}\scriptsize$\pm$#1}}
\newcommand{\grp}[1]{\multicolumn{11}{@{}l}{\textsc{#1}}\\[1pt]}
\small
\setlength{\tabcolsep}{3.1pt}
\renewcommand{\arraystretch}{1.12}

\caption{Dice (\%) of each full model and its additive EMAP projection
($N{=}500$, $k{=}3$), Absolute Recovery (AR, \%), and Dice gain over
the PET-only model of the same backbone ($\Delta$, percentage points).
Mean\,$\pm$\,s.d.\ over three folds. Bottleneck and pre-bottleneck denote
intermediate fusion at those encoder depths. Best full-model Dice and
gain per cohort are bolded. Precision, recall, and HD95 are given in the appendix
Table~\ref{tab:results_full}.}
\label{tab:results}

\begin{tabular}{@{}l rrrrr @{\hspace{6pt}} rrrrr@{}}
\toprule
& \multicolumn{5}{c}{\textbf{PSMA}}
& \multicolumn{5}{c}{\textbf{FDG}} \\
\cmidrule(lr){2-6}\cmidrule(lr){7-11}

& \multicolumn{2}{c}{Dice} & & \multicolumn{2}{c}{$\Delta$ vs.\ PET}
& \multicolumn{2}{c}{Dice} & & \multicolumn{2}{c}{$\Delta$ vs.\ PET} \\

\cmidrule(lr){2-3}\cmidrule(lr){5-6}
\cmidrule(lr){7-8}\cmidrule(lr){10-11}

Fusion & Full & EMAP & AR & Full & EMAP
       & Full & EMAP & AR & Full & EMAP \\
\midrule

\grp{U-Net}

PET only
& 50.0\tabsd{1.4} & & & & 
& 37.9\tabsd{4.0} & & & & \\

CT only
& {\color{gray}23.4}\tabsd{0.9} & & & &
& {\color{gray}17.9}\tabsd{1.4} & & & & \\

\addlinespace[3pt]

Late
& 53.4\tabsd{0.5} & 53.4\tabsd{0.5} & 100
& $+3.4$ & $+3.4$
& 42.8\tabsd{6.1} & 42.8\tabsd{6.1} & 100
& $+4.9$ & $+4.9$ \\

Bottleneck
& 56.4\tabsd{0.9} & 50.5\tabsd{1.5} & 89.5
& $+6.4$ & $+0.5$
& 52.5\tabsd{4.0} & 50.8\tabsd{2.5} & 96.7
& $+14.5$ & $+12.8$ \\

Pre-bottleneck
& 58.6\tabsd{1.0} & 53.0\tabsd{2.1} & 90.5
& $+8.6$ & $+3.0$
& 46.9\tabsd{6.3} & 46.2\tabsd{6.2} & 98.4
& $+9.0$ & $+8.3$ \\

Early
& \textbf{61.4}\tabsd{1.1} & 53.7\tabsd{1.5} & 87.5
& {\boldmath$+11.4$} & $+3.7$
& \textbf{61.9}\tabsd{1.3} & 57.3\tabsd{0.8} & 92.5
& {\boldmath$+24.0$} & $+19.4$ \\

\addlinespace[3pt]

Mirror U-Net
& 52.3\tabsd{0.9} & 52.3\tabsd{0.9} & 100
& $+2.4$ & $+2.4$
& 43.7\tabsd{5.1} & 43.7\tabsd{5.1} & 100
& $+5.8$ & $+5.8$ \\

\midrule

\grp{ViT}

PET only
& 54.6\tabsd{0.4} & & & &
& 56.9\tabsd{0.5} & & & & \\

CT only
& {\color{gray}20.7}\tabsd{0.6} & & & &
& {\color{gray}13.3}\tabsd{0.7} & & & & \\

\addlinespace[3pt]

Late
& 56.1\tabsd{1.1} & 56.1\tabsd{1.1} & 100
& $+1.6$ & $+1.6$
& 57.3\tabsd{0.6} & 57.3\tabsd{0.6} & 100
& $+0.4$ & $+0.4$ \\

Intermediate
& 56.0\tabsd{0.8} & 48.3\tabsd{3.1} & 86.1
& $+1.5$ & $-6.3$
& 57.4\tabsd{1.5} & 55.9\tabsd{0.8} & 97.4
& $+0.5$ & $-1.1$ \\

Early
& 56.7\tabsd{0.7} & 39.3\tabsd{1.5} & 69.3
& $+2.2$ & $-15.3$
& 57.6\tabsd{2.4} & 52.2\tabsd{1.5} & 90.6
& $+0.7$ & $-4.7$ \\

\bottomrule
\end{tabular}
\end{table}

\begin{figure*}[t]
\centering
\includegraphics[width=\textwidth,trim=0 5 0 5,clip, height=0.5\textheight,
    keepaspectratio]{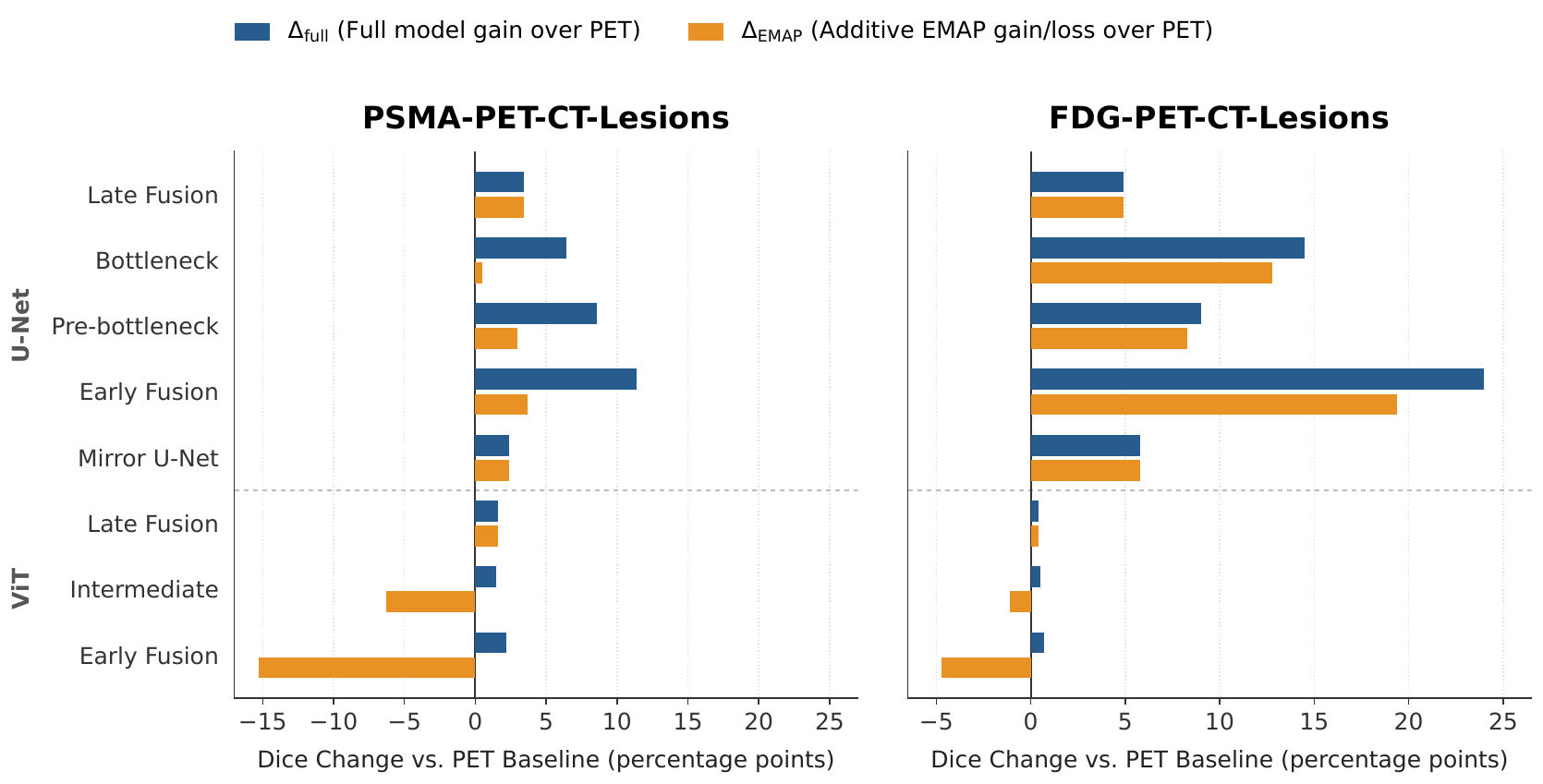}
\caption{Dice change relative to the PET-only baseline (percentage points) for each
architecture: the full model ($\Delta_{\text{full}}$, blue) and its additive EMAP
projection ($\Delta_{\text{EMAP}}$, orange) on PSMA (left) and FDG (right). Tracking $\Delta_{\text{full}}$ indicates largely additive fusion; values below zero show the additive projection underperforms PET-only, signaling non-additive cross-modal interaction.}
\label{fig:deltas}
\end{figure*}

\begin{figure*}[t]
    \centering
    \includegraphics[width=\textwidth,trim=0 20 0 20,clip,height=0.5\textheight,
    keepaspectratio]{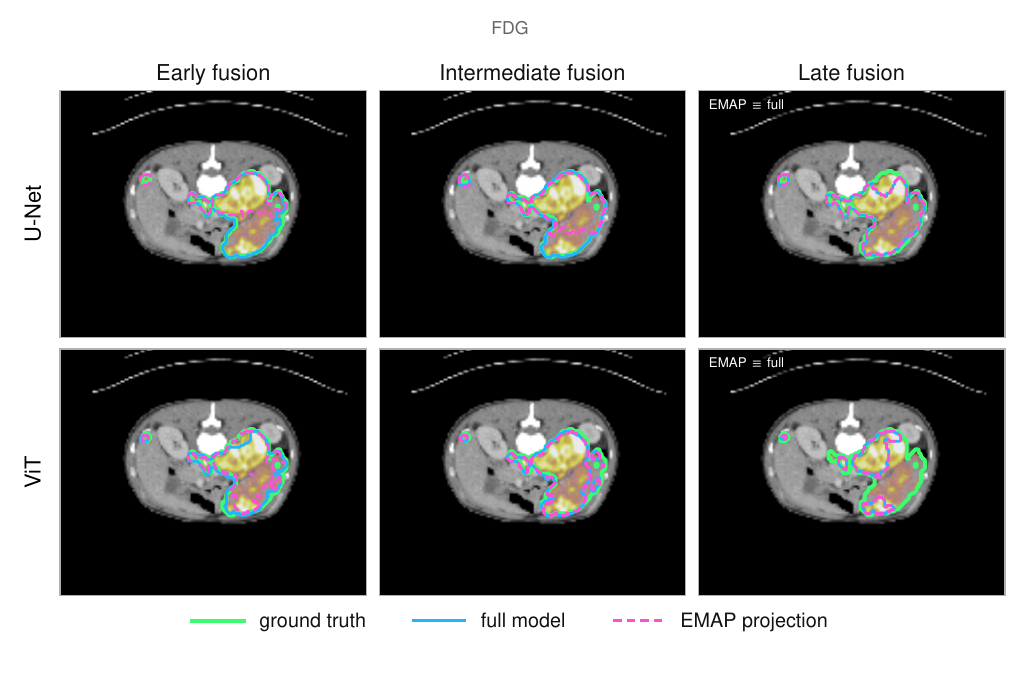}
    \caption{FDG PET/CT qualitative contours across fusion stages and backbones. Late fusion yields \texttt{EMAP = full} by construction.}
    \label{fig:qualitative}
\end{figure*}

\subsection{Datasets}
We evaluate on three PET/CT lesion-segmentation datasets: two whole-body cohorts from the autoPET benchmark and the head-and-neck HECKTOR cohort~\cite{saeed2025multimodal}.
Full per-model results on HECKTOR are reported in Appendix~\ref{app:hecktor}.
\begin{itemize}
  \item \textbf{$^{18}$F-FDG-PET/CT (\textsc{FDG-PET-CT-Lesions})~\cite{Gatidis2022fdgTCIA, Dexl481}:} Comprises $1{,}014$ whole-body studies from $900$ patients with malignant melanoma, lymphoma, or non-small-cell lung cancer, acquired at University Hospital T\"ubingen with 3D radiologist lesion annotations.
  \item \textbf{PSMA-PET/CT (\textsc{PSMA-PET-CT-Lesions})~\cite{Jeblick2024psmaTCIA}:} Comprises $597$ whole-body studies from $378$ male patients with suspected or confirmed prostate carcinoma, acquired across three clinical scanners at LMU University Hospital Munich with 3D radiologist lesion annotations.
\end{itemize}

In both datasets, CT volumes are provided resampled to the PET voxel grid, giving intrinsic anatomical alignment up to minor physiological motion. Each dataset is split at the patient level into 3 folds, retaining only axial slices containing at least one annotated lesion.

\subsection{Evaluation Procedure}
We use 2D axial slices because EMAP needs $N^2$ forward passes per subsample ($250{,}000$ for $N=500$), which is too expensive for 3D volumes. PET is converted to Standardised Uptake Values and clipped to $[0, 20]$, CT is clipped to the window $[-1000, 400]$ Hounsfield units, and both are rescaled to $[0, 1]$ and resized to $256 \times 256$. We compare a convolutional U-Net~\cite{Ronneberger2015UNet} and a ViT~\cite{Dosovitskiy2021ViT} (ViT-B/16 pretrained on ImageNet-21k, with the first 8 of 12 blocks frozen), each trained on PET only, on CT only, and with late (logit averaging), intermediate (feature-level), and early (channel concatenation) fusion. For the U-Net, we add a pre-bottleneck variant that fuses two stages earlier and Mirror U-Net (v3)~\cite{Marinov}, which combines multimodal fission with multi-task objectives during training. All models are trained with a combined Dice and binary cross-entropy loss (see Table~\ref{tab:loss_ablation} for a loss ablation) and early stopping on the validation loss; augmentation, optimisation, and architecture details are given in the Appendix.

\subsection{Metrics}
We compute per-slice Dice, precision, recall, and the 95th percentile Hausdorff distance (HD95) for the full model and its projection, averaged over slices and repeats. Absolute Recovery, $\mathrm{AR} = \mathrm{Dice}(\hat{f}) / \mathrm{Dice}(f)$, is the fraction of Dice retained by the projection. Because a strong single modality alone already yields a high AR, we also measure gains over a PET-only model of the same backbone, $\Delta_{\text{full}} = \mathrm{Dice}(f) - \mathrm{Dice}_{\text{PET}}$ and $\Delta_{\text{EMAP}} = \mathrm{Dice}(\hat{f}) - \mathrm{Dice}_{\text{PET}}$: the total benefit of adding CT and the part of it retained by an additive combination, so that $\Delta_{\text{full}} - \Delta_{\text{EMAP}}$ is the part that requires cross-modal interaction.

\subsection{Results and Discussion}
\label{sec:results}

Table~\ref{tab:results} reports all models on both cohorts, Figure~\ref{fig:deltas} shows each model's Dice change over the PET-only model of the same backbone, and Figure~\ref{fig:qualitative} shows example FDG contours of full models and their additive projections. CT alone gives weak lesion segmentation (Dice $23.4\%$ and $17.9\%$ on PSMA and FDG for U-Net; $20.7\%$ and $13.3\%$ for ViT), far below PET alone ($50.0\%$ and $37.9\%$; $54.6\%$ and $56.9\%$), so PET carries most of the lesion signal. As expected for an additive model, EMAP recovers every late-fusion model exactly ($\mathrm{AR}=100\%$). Mirror U-Net also gives $\mathrm{AR}=100\%$, but for a different reason: in our implementation, its segmentation output does not change when the CT input is replaced, so there is no interaction at inference for EMAP to remove, and its gain over PET alone ($+2.4$ points on PSMA, $+5.8$ on FDG) comes from training with CT-dependent auxiliary tasks.

Across fusion stages, the gain from adding CT to U-Net grows the earlier the modalities are fused: from late to early fusion, it rises from $+3.4$ to $+11.4$ points over PET alone on PSMA and from $+4.9$ to $+24.0$ points on FDG, with the intermediate variants in between. Early fusion gives the highest Dice of all models on both cohorts. The ViT models gain much less from CT, between $+1.5$ and $+2.2$ points on PSMA and between $+0.4$ and $+0.7$ points on FDG, starting from a stronger PET-only baseline.

Removing cross-modal interaction with EMAP affects the models very differently. For U-Net on PSMA, most of the gain from CT disappears: early fusion keeps $3.7$ of its $11.4$ points, the pre-bottleneck model $3.0$ of $8.6$, and the bottleneck model $0.5$ of $6.4$, so about two-thirds or more of the benefit of CT requires interaction. On FDG, most of the gain remains: early fusion keeps $19.4$ of $24.0$ points and the bottleneck model $12.8$ of $14.5$, so about one-fifth or less requires interaction. AR does not show this difference, staying between $87.5\%$ and $96.7\%$ for all U-Net models on both cohorts, because the PET-driven part of the prediction is already strong. For the ViT intermediate and early fusion models, the additive projection falls below PET alone, by $6.3$ and $15.3$ points on PSMA and by $1.1$ and $4.7$ points on FDG. In every model with interaction, the projection lowers recall (e.g., from $70.5\%$ to $57.0\%$ for U-Net early fusion and from $64.8\%$ to $36.7\%$ for ViT early fusion on PSMA), meaning that the additive approximation misses lesions that the full model finds (Table~\ref{tab:results_full}).

Crucially, reliance on interaction depends on the task rather than on the architecture alone: the same U-Net designs rely on interaction for most of their gain on PSMA but for only a small part of it on FDG. The relative importance of additive and interactive learning therefore appears to be task-, disease-, and modality-dependent, rather than simply a property of the network architecture. One possible explanation is that the two cohorts pose different problems: PSMA lesions are often small and close to organs with high physiological tracer uptake, where the meaning of an uptake value depends on the surrounding anatomy, whereas many FDG lesions may be identifiable from PET alone, with CT adding largely independent evidence.

In our experiments, the designs intended to strengthen fusion did not make better use of CT. ViTs, whose additive projections dropped below PET alone, mix the two modalities heavily but turn little of this into better segmentation than PET alone. The plain early-fusion U-Net gave both the best Dice and the largest gain from CT.

\paragraph{Implications.}
For machine learning, these results show that overall accuracy is not enough to understand a fusion model: models with similar Dice can use their inputs in very different ways, and a gain from adding a modality need not come from interaction. We therefore suggest reporting fusion models together with their gain over the strongest single-modality model and the gain of their additive approximation. For medical imaging, they suggest that a simple early-fusion network is a strong starting point compared with more elaborate fusion designs, and that how much a model relies on interaction should be checked for each task rather than assumed.

\paragraph{Limitations.}
Like the original EMAP, our projection pairs PET and CT slices across patients and body positions, evaluating the network on unseen combinations. Restricting partners to corresponding anatomical levels changed projected Dice by only $0.2$ points for the PSMA early-fusion U-Net (Appendix C), suggesting that anatomical mismatch does not explain the projection drop, although this was tested on one model only. Our analysis further uses 2D lesion-containing slices to make the $N^2$ forward passes feasible; thus, results are not directly comparable to volume-level autoPET evaluations. Finally, coverage is limited to two tracers, three folds, and one ViT configuration.

\section{Conclusion}
\label{sec:conclusion}

We adapted EMAP to dense segmentation to test whether PET/CT fusion networks learn cross-modal interaction or mostly add up evidence from each modality. With early fusion, adding CT improved U-Net segmentation by 11.4 points on PSMA and 24.0 on FDG, but the share of this gain that required interaction differed strongly between the tracers, from about two-thirds on PSMA to about one-fifth on FDG, and more complex fusion designs did not make better use of CT. More broadly, how much a fusion model relies on interaction appears to depend on the task rather than only on its architecture, and it cannot be read from overall accuracy. In future work, we plan to extend the anatomy-matched analysis to all models, move to 3D models, and examine where interaction occurs, for example across anatomical sites such as the lung and pelvis.

\bibliography{midl2025_217}

\section*{Appendix}

\paragraph{A. Implementation details.}
\label{Implementation details}
During training, slices undergo random horizontal and vertical flips ($p = 0.5$ each) and random $90^\circ$-multiple rotations~\cite{Zhong2019PETCT}, followed by additive uniform jitter of $[-0.05, 0.05]$ on PET and additive Gaussian noise ($\sigma = 0.01$) on CT before re-clipping to $[0, 1]$~\cite{Isensee2021nnUNet}. All models are trained for up to $250$ epochs with early stopping (patience $10$ on validation loss) under a combined Dice and binary cross-entropy loss. Convolutional models use Adam~\cite{kingma2015iclr-adam} ($\text{lr}=10^{-5}$, no weight decay). ViT models use AdamW~\cite{loshchilov2019iclr-decoupled} ($\text{weight decay}=0.05$ on weight matrices only) with a learning rate of $10^{-4}$ for the randomly initialized decoder and layer-wise learning-rate decay~\cite{Bao2022BEiT} across transformer blocks (from $10^{-5}$ at the deepest block and final normalization layer, decaying by $0.75\times$ per shallower block to $3.2 \times 10^{-6}$ at the patch and position embeddings). The ViT models use the \texttt{vit\_base\_patch16\_224.augreg\_in21k} backbone~\cite{steiner2022tmlr-train} with stochastic depth ($0.1$)~\cite{huang2016deepnetworksstochasticdepth}, freezing the first $8$ of $12$ transformer blocks and fine-tuning the embeddings, class token, last $4$ blocks, and final normalization layer. In the intermediate-fusion ViT, PET and CT are encoded separately, $16 \times 16$ spatial token maps are extracted after blocks $\{2, 5, 8, 11\}$ (dropping the class token), projected and upsampled through $1 \times 1$ convolutions into a multi-scale pyramid~\cite{Ranftl2021DPT}, and fused across all four levels plus a full-resolution stem using squeeze-and-excitation gating~\cite{Hu2018SENet}.

\label{app:hecktor}
    \begingroup
    \newcommand{\tabsd}[1]{\,{\color{gray}\scriptsize$\pm$#1}}
    \small
    \setlength{\tabcolsep}{4pt}
    \renewcommand{\arraystretch}{1.1}
    \setlength{\LTcapwidth}{\textwidth}
    \begin{longtable}{@{\extracolsep{\fill}}l rrrr rr@{}}
    \caption{Full models and their additive EMAP projections (indented \emph{EMAP} lines; $N{=}500$, $k{=}3$). Dice, precision, recall, and AR in \%; HD95 in pixels; $\Delta$: Dice gain over the PET-only model of the same backbone, in percentage points. Mean\,$\pm$\,s.d. $^{\dagger}$Projection identical to the full model (AR\,=\,100\%). Bold: best full model per column and cohort.}
    \label{tab:results_full} \\
    \toprule
    Model & Dice $\uparrow$ & Precision $\uparrow$ & Recall $\uparrow$ & HD95 $\downarrow$ & AR & $\Delta$ vs.\ PET \\
    \midrule
    \endfirsthead
    \toprule
    Model & Dice $\uparrow$ & Precision $\uparrow$ & Recall $\uparrow$ & HD95 $\downarrow$ & AR & $\Delta$ vs.\ PET \\
    \midrule
    \endhead
    \midrule
    \multicolumn{7}{r@{}}{\footnotesize\itshape continued on next page} \\
    \endfoot
    \bottomrule
    \endlastfoot
    \multicolumn{7}{@{}l}{\textbf{PSMA}} \\
    \multicolumn{7}{@{}l}{\textsc{U-Net}} \\
    \quad PET only & 50.0\tabsd{1.4} & 45.0\tabsd{1.5} & 76.0\tabsd{1.9} & 23.7\tabsd{0.6} & & \\
    \quad{\color{gray}CT only} & {\color{gray}23.4}\tabsd{0.9} & {\color{gray}21.0}\tabsd{2.0} & {\color{gray}40.9}\tabsd{4.6} & {\color{gray}36.0}\tabsd{1.5} & & \\
    \quad Late fusion$^{\dagger}$ & 53.4\tabsd{0.5} & 48.9\tabsd{0.3} & 76.1\tabsd{1.5} & 21.8\tabsd{0.6} & 100 & $+3.4$ \\
    \quad Bottleneck & 56.4\tabsd{0.9} & 50.9\tabsd{2.0} & 78.6\tabsd{1.1} & 20.5\tabsd{1.2} & & $+6.4$ \\
    \qquad{\color{gray}\itshape EMAP} & 50.5\tabsd{1.5} & 57.5\tabsd{2.8} & 59.7\tabsd{2.4} & 22.6\tabsd{1.0} & 89.5 & $+0.5$ \\
    \quad Pre-bottleneck & 58.6\tabsd{1.0} & 52.9\tabsd{2.6} & \textbf{80.1}\tabsd{2.0} & 18.9\tabsd{0.1} & & $+8.6$ \\
    \qquad{\color{gray}\itshape EMAP} & 53.0\tabsd{2.1} & 54.5\tabsd{1.7} & 67.7\tabsd{3.1} & 21.4\tabsd{1.3} & 90.5 & $+3.0$ \\
    \quad Early fusion & \textbf{61.4}\tabsd{1.1} & \textbf{62.5}\tabsd{1.1} & 70.5\tabsd{3.0} & \textbf{15.3}\tabsd{0.7} & & {\boldmath$+11.4$} \\
    \qquad{\color{gray}\itshape EMAP} & 53.7\tabsd{1.5} & 63.5\tabsd{0.6} & 57.0\tabsd{2.8} & 20.2\tabsd{0.4} & 87.5 & $+3.7$ \\
    \quad Mirror U-Net$^{\dagger}$ & 52.3\tabsd{0.9} & 47.3\tabsd{0.3} & 76.4\tabsd{1.2} & 23.4\tabsd{0.9} & 100 & $+2.4$ \\
    \addlinespace[2pt]
    \multicolumn{7}{@{}l}{\textsc{ViT}} \\
    \quad PET only & 54.6\tabsd{0.4} & 53.2\tabsd{0.9} & 72.1\tabsd{2.1} & 22.3\tabsd{1.3} & & \\
    \quad{\color{gray}CT only} & {\color{gray}20.7}\tabsd{0.6} & {\color{gray}21.7}\tabsd{1.4} & {\color{gray}29.3}\tabsd{3.3} & {\color{gray}34.4}\tabsd{1.0} & & \\
    \quad Late fusion$^{\dagger}$ & 56.1\tabsd{1.1} & 57.1\tabsd{1.8} & 69.3\tabsd{3.1} & 19.8\tabsd{0.9} & 100 & $+1.6$ \\
    \quad Intermediate & 56.0\tabsd{0.8} & 56.0\tabsd{2.1} & 71.6\tabsd{1.2} & 20.4\tabsd{1.6} & & $+1.5$ \\
    \qquad{\color{gray}\itshape EMAP} & 48.3\tabsd{3.1} & 64.7\tabsd{4.7} & 50.4\tabsd{6.7} & 22.8\tabsd{0.1} & 86.1 & $-6.3$ \\
    \quad Early fusion & 56.7\tabsd{0.7} & 62.5\tabsd{1.4} & 64.8\tabsd{1.6} & 16.3\tabsd{0.5} & & $+2.2$ \\
    \qquad{\color{gray}\itshape EMAP} & 39.3\tabsd{1.5} & 73.7\tabsd{1.3} & 36.7\tabsd{1.8} & 23.1\tabsd{0.9} & 69.3 & $-15.3$ \\
    \\
    \\
    \multicolumn{7}{@{}l}{\textbf{FDG}} \\
    \multicolumn{7}{@{}l}{\textsc{U-Net}} \\
    \quad PET only & 37.9\tabsd{4.0} & 30.7\tabsd{4.5} & \textbf{85.4}\tabsd{4.1} & 34.9\tabsd{5.5} & & \\
    \quad{\color{gray}CT only} & {\color{gray}17.9}\tabsd{1.4} & {\color{gray}17.1}\tabsd{1.4} & {\color{gray}26.8}\tabsd{3.7} & {\color{gray}30.4}\tabsd{0.6} & & \\
    \quad Late fusion$^{\dagger}$ & 42.8\tabsd{6.1} & 35.8\tabsd{6.7} & 82.2\tabsd{1.4} & 31.8\tabsd{5.2} & 100 & $+4.9$ \\
    \quad Bottleneck & 52.5\tabsd{4.0} & 45.1\tabsd{4.7} & 82.0\tabsd{1.5} & 24.5\tabsd{2.8} & & $+14.5$ \\
    \qquad{\color{gray}\itshape EMAP} & 50.8\tabsd{2.5} & 46.2\tabsd{4.1} & 77.4\tabsd{2.5} & 26.4\tabsd{2.8} & 96.7 & $+12.8$ \\
    \quad Pre-bottleneck & 46.9\tabsd{6.3} & 39.4\tabsd{6.7} & 82.5\tabsd{1.2} & 27.5\tabsd{3.2} & & $+9.0$ \\
    \qquad{\color{gray}\itshape EMAP} & 46.2\tabsd{6.2} & 40.5\tabsd{7.5} & 79.1\tabsd{1.5} & 28.5\tabsd{4.2} & 98.4 & $+8.3$ \\
    \quad Early fusion & 61.9\tabsd{1.3} & 64.9\tabsd{1.1} & 67.9\tabsd{3.1} & 15.0\tabsd{0.3} & & {\boldmath$+24.0$} \\
    \qquad{\color{gray}\itshape EMAP} & 57.3\tabsd{0.8} & 64.2\tabsd{0.7} & 63.8\tabsd{2.2} & 17.8\tabsd{0.8} & 92.5 & $+19.4$ \\
    \quad Mirror U-Net$^{\dagger}$ & 43.7\tabsd{5.1} & 37.1\tabsd{7.1} & 81.0\tabsd{3.8} & 29.0\tabsd{5.8} & 100 & $+5.8$ \\
    \addlinespace[2pt]
    \multicolumn{7}{@{}l}{\textsc{ViT}} \\
    \quad PET only & 56.9\tabsd{0.5} & 58.1\tabsd{1.8} & 69.2\tabsd{0.6} & 21.2\tabsd{0.9} & & \\
    \quad{\color{gray}CT only} & {\color{gray}13.3}\tabsd{0.7} & {\color{gray}15.3}\tabsd{0.8} & {\color{gray}16.3}\tabsd{1.2} & {\color{gray}31.4}\tabsd{4.0} & & \\
    \quad Late fusion$^{\dagger}$ & 57.3\tabsd{0.6} & 61.2\tabsd{1.9} & 65.7\tabsd{0.8} & 20.4\tabsd{0.6} & 100 & $+0.4$ \\
    \quad Intermediate & 57.4\tabsd{1.5} & 55.9\tabsd{2.6} & 72.0\tabsd{1.1} & 22.9\tabsd{1.9} & & $+0.5$ \\
    \qquad{\color{gray}\itshape EMAP} & 55.9\tabsd{0.8} & 59.2\tabsd{1.7} & 65.1\tabsd{2.7} & 23.0\tabsd{0.7} & 97.4 & $-1.1$ \\
    \quad Early fusion & 57.6\tabsd{2.4} & 62.6\tabsd{1.4} & 63.7\tabsd{4.0} & 18.1\tabsd{1.2} & & $+0.7$ \\
    \qquad{\color{gray}\itshape EMAP} & 52.2\tabsd{1.5} & 66.4\tabsd{1.6} & 53.6\tabsd{3.4} & 19.8\tabsd{0.6} & 90.6 & $-4.7$ \\
        \midrule
    \multicolumn{7}{@{}l}{\textbf{HECKTOR}} \\
    \multicolumn{7}{@{}l}{\textsc{U-Net}} \\
    \quad PET only & 60.9\tabsd{0.8} & 58.6\tabsd{1.3} & 73.9\tabsd{2.2} & 10.7\tabsd{0.4} & & \\
    \quad{\color{gray}CT only} & {\color{gray}40.0}\tabsd{0.8} & {\color{gray}37.3}\tabsd{1.7} & {\color{gray}54.5}\tabsd{2.6} & {\color{gray}16.6}\tabsd{0.3} & & \\
    \quad Late fusion$^{\dagger}$ & 61.3\tabsd{0.9} & 59.2\tabsd{2.6} & 73.5\tabsd{2.3} & 11.2\tabsd{0.7} & 100 & $+0.4$ \\
    \quad Intermediate & 62.9\tabsd{0.9} & 61.2\tabsd{1.1} & 74.1\tabsd{2.6} & 10.1\tabsd{0.2} & & $+2.1$ \\
    \qquad{\color{gray}\itshape EMAP} & 56.0\tabsd{1.5} & 72.5\tabsd{1.2} & 54.8\tabsd{2.8} & 11.4\tabsd{0.8} & 88.9 & $-4.9$ \\
    \quad Early fusion & \textbf{63.6}\tabsd{0.7} & 65.0\tabsd{0.6} & 71.1\tabsd{1.3} & \textbf{9.8}\tabsd{0.1} & & {\boldmath$+2.7$} \\
    \qquad{\color{gray}\itshape EMAP} & 52.6\tabsd{2.3} & 77.5\tabsd{1.7} & 50.7\tabsd{3.4} & 10.3\tabsd{0.8} & 82.6 & $-8.3$ \\
    \quad Mirror U-Net$^{\dagger}$ & 61.3\tabsd{0.5} & 60.1\tabsd{1.5} & 72.7\tabsd{2.2} & 10.5\tabsd{0.1} & 100 & $+0.4$ \\
    \addlinespace[2pt]
    \multicolumn{7}{@{}l}{\textsc{ViT}} \\
    \quad PET only & 59.9\tabsd{0.5} & 63.1\tabsd{0.9} & 67.6\tabsd{1.2} & 11.2\tabsd{0.4} & & \\
    \quad{\color{gray}CT only} & {\color{gray}29.1}\tabsd{2.0} & {\color{gray}31.6}\tabsd{2.2} & {\color{gray}35.4}\tabsd{4.9} & {\color{gray}19.5}\tabsd{0.6} & & \\
    \quad Late fusion$^{\dagger}$ & 59.8\tabsd{0.2} & 58.7\tabsd{1.6} & 73.4\tabsd{2.1} & 14.7\tabsd{1.8} & 100 & $-0.1$ \\
    \quad Intermediate & 60.9\tabsd{1.0} & 62.2\tabsd{2.0} & 69.0\tabsd{1.5} & 12.6\tabsd{0.8} & & $+1.0$ \\
    \qquad{\color{gray}\itshape EMAP} & 56.5\tabsd{0.4} & 74.7\tabsd{0.4} & 54.2\tabsd{1.6} & 11.4\tabsd{0.6} & 92.8 & $-3.4$ \\
    \quad Early fusion & 59.4\tabsd{1.2} & \textbf{68.5}\tabsd{1.5} & 62.9\tabsd{2.5} & 10.8\tabsd{0.5} & & $-0.5$ \\
    \qquad{\color{gray}\itshape EMAP} & 50.0\tabsd{2.5} & 82.2\tabsd{3.2} & 45.2\tabsd{3.3} & 11.1\tabsd{1.4} & 84.3 & $-9.9$ \\
    \bottomrule
\end{longtable}
\endgroup

\begin{figure*}[t]
\centering
\includegraphics[width=\textwidth,trim=0 5 0 5,clip,height=0.5\textheight,
    keepaspectratio]{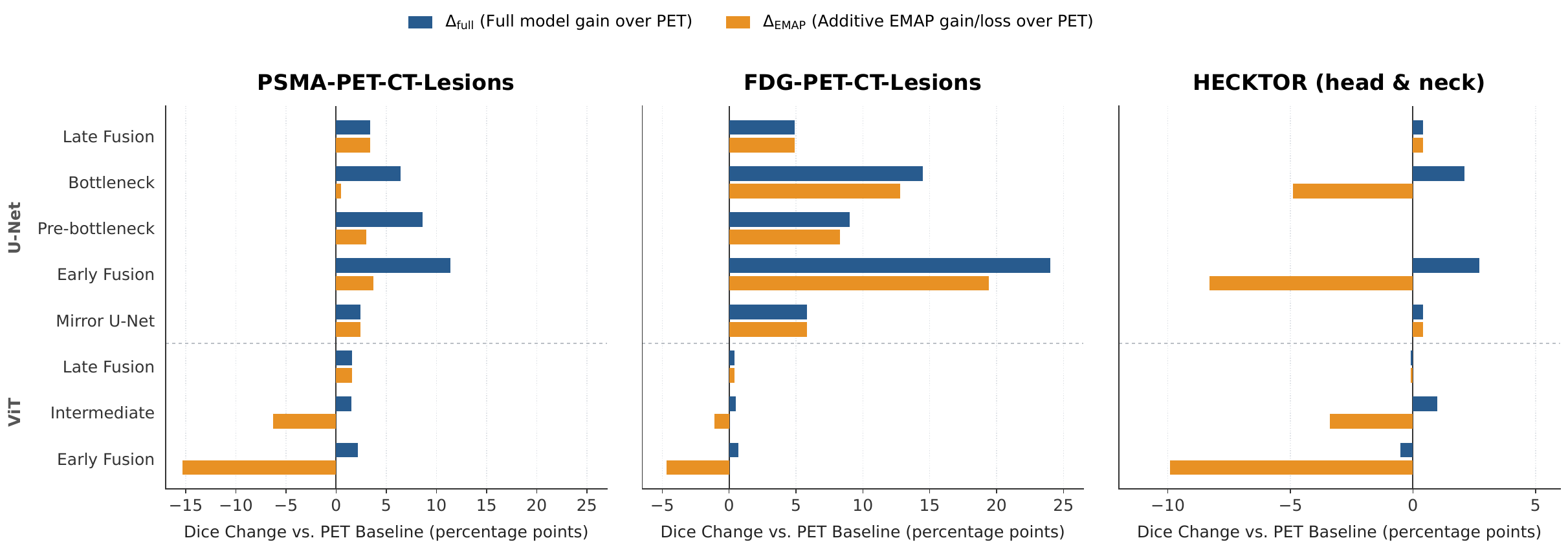}
\caption{Dice change relative to the PET-only baseline (percentage points) for each
architecture: the full model ($\Delta_{\text{full}}$, blue) and its additive EMAP
projection ($\Delta_{\text{EMAP}}$, orange) on PSMA (left), FDG (middle), and
HECKTOR (right). Where $\Delta_{\text{EMAP}}$ tracks $\Delta_{\text{full}}$, fusion
is largely additive; an $\Delta_{\text{EMAP}}$ below zero means the additive
projection underperforms the PET-only baseline, signaling reliance on non-additive
cross-modal interaction.}
\label{fig:full_deltas}
\end{figure*}

\FloatBarrier
\paragraph{B. Loss Function Ablation}
\label{sec:loss_ablation}

To confirm that the cross-modal interaction patterns in Table~\ref{tab:results_full} are not artifacts of the $\mathrm{Dice}+\mathrm{BCE}$ objective, we ablate PSMA early-fusion models trained with an equal-weighted combination of Boundary Difference over Union ($\mathrm{BDoU}$)~\cite{BDOU} and Focal Tversky loss ($\mathrm{FTL}$)~\cite{abraham2018novelfocaltverskyloss}.

All runs use a linear learning-rate warmup from $\eta_{\min}$ to $\eta_{0}$ over $N_{\mathrm{warm}}$ epochs followed by cosine annealing to $\eta_{\min}$ over $N_{\mathrm{epochs}} - N_{\mathrm{warm}}$ epochs (or pure cosine annealing when $N_{\mathrm{warm}} = 0$). Let $p_i \in [0,1]$ and $g_i \in \{0,1\}$ denote predicted foreground probabilities and binary targets, with soft counts $\mathrm{TP} = \sum_i p_i g_i$, $\mathrm{FP} = \sum_i p_i(1 - g_i)$, and $\mathrm{FN} = \sum_i (1 - p_i)g_i$. For $\mathrm{FTL}$, we set $(\alpha, \beta, \gamma, \epsilon) = (0.3, 0.7, \tfrac{4}{3}, 10^{-6})$, penalizing false negatives more heavily than false positives ($\beta > \alpha$) to improve small-lesion sensitivity:
\begin{equation}
  \mathcal{L}_{\mathrm{FTL}} = \mathbb{E}\!\left[\left(1 - \frac{\mathrm{TP} + \epsilon}{\mathrm{TP} + \alpha\,\mathrm{FP} + \beta\,\mathrm{FN} + \epsilon}\right)^{\gamma}\right].
\end{equation}
For $\mathrm{BDoU}$ ($C = 2$ classes), boundary pixels are extracted via a $3\times 3$ 4-connectivity cross kernel (4-neighborhood sum $< 4$), yielding boundary count $n_{\mathrm{b}}$, mask area $n_{\mathrm{s}}$, and adaptive weight $\alpha_{\mathrm{ada}} = \min\!\big(0.8,\, 2\big[1 - \frac{n_{\mathrm{b}} + \epsilon_{\mathrm{s}}}{n_{\mathrm{s}} + \epsilon_{\mathrm{s}}}\big] - 1\big)$ with $\epsilon_{\mathrm{s}} = 10^{-5}$. Averaging across foreground and background channels gives:
\begin{equation}
  \mathcal{L}_{\mathrm{BDoU}} = \frac{1}{2}\sum_{c \in \{0,1\}} \frac{\|p^{(c)}\|_{2}^{2} + \|g^{(c)}\|_{2}^{2} - 2\langle p^{(c)}, g^{(c)}\rangle + \epsilon_{\mathrm{s}}}{\|p^{(c)}\|_{2}^{2} + \|g^{(c)}\|_{2}^{2} - (1 + \alpha_{\mathrm{ada}})\langle p^{(c)}, g^{(c)}\rangle + \epsilon_{\mathrm{s}}},
\end{equation}
trained jointly as $\mathcal{L}_{\mathrm{comb}} = 0.5\,\mathcal{L}_{\mathrm{BDoU}} + 0.5\,\mathcal{L}_{\mathrm{FTL}}$.

\begin{figure*}[t]
  \centering
  \includegraphics[width=\textwidth, trim=0 20 0 20,clip, height=0.38\textheight,
    keepaspectratio,]{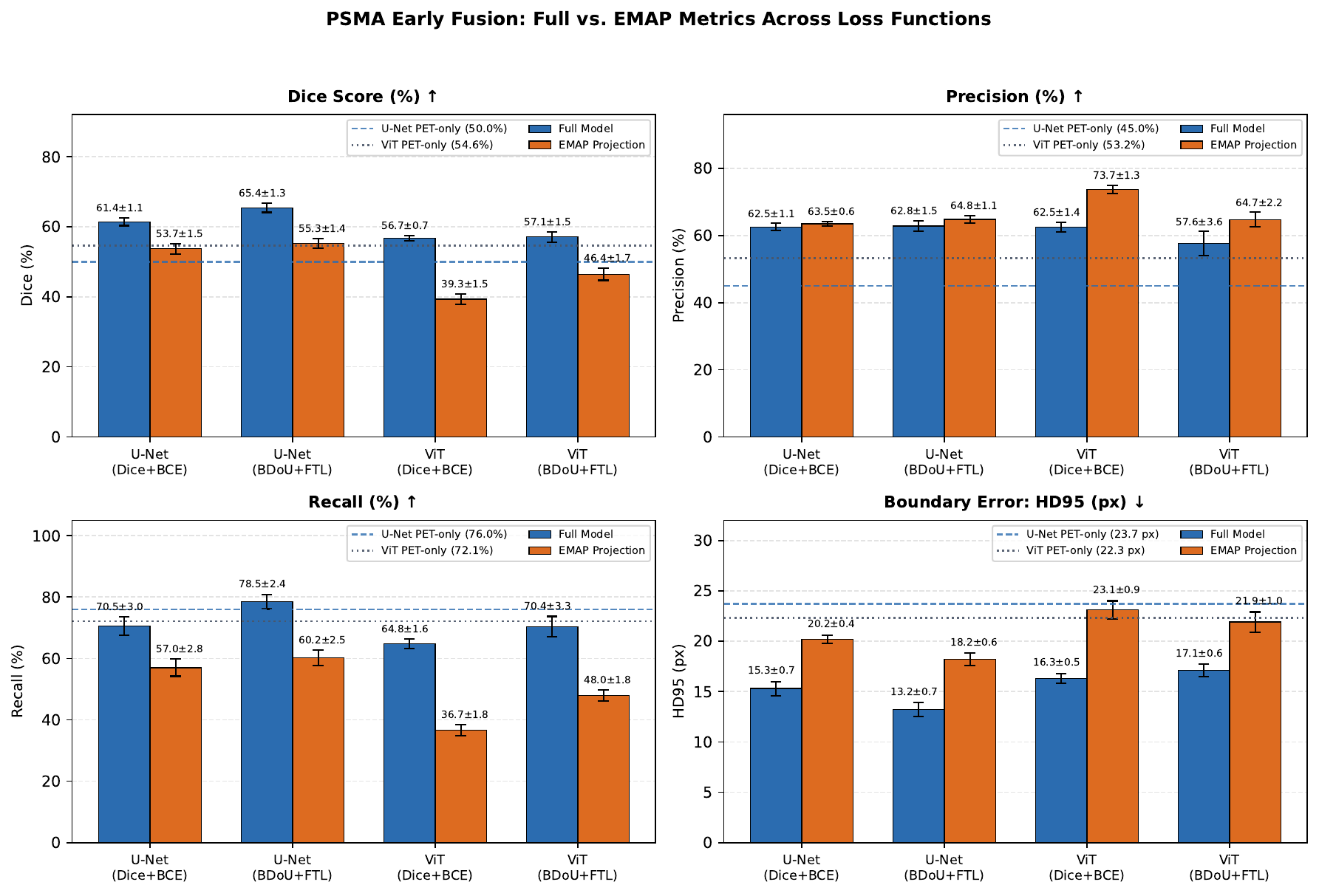}
  \caption{PSMA early-fusion loss ablation comparing $\mathrm{Dice}+\mathrm{BCE}$ and $\mathrm{BDoU}+\mathrm{FTL}$ across full models and EMAP projections for Dice ($\uparrow$), Precision ($\uparrow$), Recall ($\uparrow$), and HD95 ($\downarrow$). Dashed and dotted reference lines indicate unimodal PET-only Dice baselines for U-Net ($50.0\%$) and ViT ($54.6\%$).}
  \label{fig:loss_ablation_all_metrics}
\end{figure*}

Table~\ref{tab:loss_ablation} and Figure~\ref{fig:loss_ablation_all_metrics} summarizes the observed results.
Replacing $\mathrm{Dice}+\mathrm{BCE}$ with $\mathcal{L}_{\mathrm{BDoU}} + \mathcal{L}_\mathrm{FTL}$ shifts operating points in line with false-negative weighting ($\beta = 0.7$) and boundary supervision while preserving architectural divergence under EMAP. For Dice ($\uparrow$), $\mathcal{L}_{\mathrm{BDoU}} + \mathcal{L}_\mathrm{FTL}$ improves full-model performance on both U-Net ($61.4 \to 65.4\%$; $\Delta_{\mathrm{full}} = +15.4$\,pp over PET-only at $50.0\%$) and ViT ($56.7 \to 57.1\%$; $\Delta_{\mathrm{full}} = +2.5$\,pp over PET-only at $54.6\%$). Under EMAP, ViT recovers a larger share of its full-model score ($\mathrm{AR}$: $69.3\% \to 81.4\%$) but still drops $10.6$\,pp to $46.4\%$ ($\Delta_{\mathrm{EMAP}} = -8.2$\,pp vs.\ PET-only), whereas U-Net retains $55.3\%$ Dice ($\mathrm{AR} = 84.6\%$, $\Delta_{\mathrm{EMAP}} = +5.3$\,pp) above its unimodal baseline. Higher false-negative weighting also increases full-model recall ($\uparrow$) on U-Net ($70.5 \to 78.5\%$) and ViT ($64.8 \to 70.4\%$), while EMAP projection lowers recall ($78.5 \to 60.2\%$ and $70.4 \to 48.0\%$) and raises precision ($\uparrow$, $62.8 \to 64.8\%$ and $57.6 \to 64.7\%$), indicating that non-additive fusion mainly supports lesion sensitivity. Finally, $\mathcal{L}_{\mathrm{BDoU}}$ sharpens full-model $\mathrm{HD95}$ ($\downarrow$) on U-Net ($15.3 \to 13.2$\,px) and reaches $17.1$\,px on ViT, whereas EMAP raises boundary error for both backbones ($18.2$\,px and $21.9$\,px).

\begin{table}[!tbp]
  \centering
  \newcommand{\tabsd}[1]{\,{\color{gray}\tiny$\pm$#1}}
  \footnotesize
  \setlength{\tabcolsep}{3pt}
  \caption{PSMA early-fusion loss ablation ($N{=}500, k{=}3$; 3-fold mean\,$\pm$\,s.d.) corresponding to Figure~\ref{fig:loss_ablation_all_metrics}. $\Delta$ denotes Dice change (pp) relative to PET-only ($50.0\pm1.4\%$ U-Net, $54.6\pm0.4\%$ ViT). Best overall values in \textbf{bold}.}
  \label{tab:loss_ablation}
  \begin{tabular}{ll rrrr rr}
    \toprule
    Backbone & Loss / Eval & Dice $\uparrow$ & Prec. $\uparrow$ & Rec. $\uparrow$ & HD95 $\downarrow$ & AR (\%) & $\Delta$ vs.\ PET \\
    \midrule
    \multirow{4}{*}{U-Net} & $\mathrm{Dice{+}BCE}$ (Full) & 61.4\tabsd{1.1} & 62.5\tabsd{1.1} & 70.5\tabsd{3.0} & 15.3\tabsd{0.7} & & $+11.4$ \\
     & $\mathrm{Dice{+}BCE}$ (\emph{EMAP}) & 53.7\tabsd{1.5} & 63.5\tabsd{0.6} & 57.0\tabsd{2.8} & 20.2\tabsd{0.4} & \textbf{87.5} & $+3.7$ \\
     & $\mathcal{L}_{\mathrm{BDoU}}{+}\mathcal{L}_\mathrm{FTL}$ (Full) & \textbf{65.4}\tabsd{1.3} & 62.8\tabsd{1.5} & \textbf{78.5}\tabsd{2.4} & \textbf{13.2}\tabsd{0.7} & & \textbf{+15.4} \\
     & $\mathcal{L}_{\mathrm{BDoU}}{+}\mathcal{L}_\mathrm{FTL}$ (\emph{EMAP}) & 55.3\tabsd{1.4} & 64.8\tabsd{1.1} & 60.2\tabsd{2.5} & 18.2\tabsd{0.6} & 84.6 & $+5.3$ \\
    \midrule
    \multirow{4}{*}{ViT} & $\mathrm{Dice{+}BCE}$ (Full) & 56.7\tabsd{0.7} & 62.5\tabsd{1.4} & 64.8\tabsd{1.6} & 16.3\tabsd{0.5} & & $+2.2$ \\
     & $\mathrm{Dice{+}BCE}$ (\emph{EMAP}) & 39.3\tabsd{1.5} & \textbf{73.7}\tabsd{1.3} & 36.7\tabsd{1.8} & 23.1\tabsd{0.9} & 69.3 & $-15.3$ \\
     & $\mathcal{L}_{\mathrm{BDoU}}{+}\mathcal{L}_\mathrm{FTL}$ (Full) & 57.1\tabsd{1.5} & 57.6\tabsd{3.6} & 70.4\tabsd{3.3} & 17.1\tabsd{0.6} & & $+2.5$ \\
     & $\mathcal{L}_{\mathrm{BDoU}}{+}\mathcal{L}_\mathrm{FTL}$ (\emph{EMAP}) & 46.4\tabsd{1.7} & 64.7\tabsd{2.2} & 48.0\tabsd{1.8} & 21.9\tabsd{1.0} & 81.4 & $-8.2$ \\
    \bottomrule
  \end{tabular}
\end{table}

\paragraph{C. Anatomy-Matched EMAP Ablation}
\label{sec:anatomy_emap}

As noted in Section~\ref{sec:methodology}, standard EMAP pairs each PET slice with randomly sampled CT slices across patients and axial levels, querying the network on anatomically mismatched combinations. To test whether the drop under EMAP is caused by these anatomically mismatched combinations rather than by lost interaction, we evaluate an anatomy-matched variant on the PSMA early-fusion U-Net trained with $\mathcal{L}_{\mathrm{comb}}$ (Appendix B), restricting the partners in Eq.~\eqref{eq:emap} to slices from corresponding anatomical levels across subjects.

Anatomy-matched EMAP closely reproduces standard unmatched EMAP across all four metrics: Dice ($55.1\pm0.6\%$ vs.\ $55.3\pm1.4\%$), Precision ($64.4\%$ vs.\ $64.8\%$), Recall ($59.4\%$ vs.\ $60.2\%$), and $\mathrm{HD95}$ ($18.0$\,px vs.\ $18.2$\,px), retaining an almost identical additive recovery ($\mathrm{AR} = 84.2\%$ vs.\ $84.6\%$; $\Delta_{\mathrm{EMAP}} = +5.1$\,pp vs.\ $+5.3$\,pp relative to the $50.0\%$ PET-only baseline). This model relies on interaction to a similar degree as its Dice+BCE counterpart in Table~\ref{tab:results} (it keeps $5.3$ of its $15.4$-point gain under the projection, compared with $3.7$ of $11.4$), so the check applies to our main finding. The drop relative to the full model ($65.4\%$ Dice, $78.5\%$ recall) is therefore not explained by gross anatomical mismatch between paired slices.
\begin{figure*}[t]
  \centering
  \begin{minipage}[t]{0.48\textwidth}
    \centering
    \includegraphics[width=\linewidth, height=0.23\textheight, keepaspectratio]{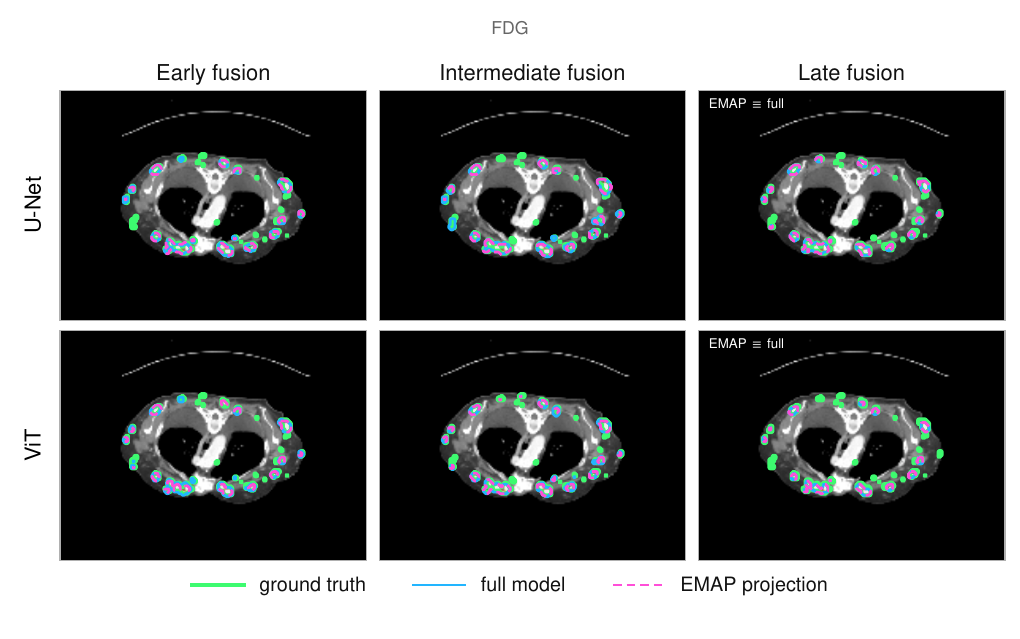}
    \vspace{2mm}

    \includegraphics[width=\linewidth, height=0.23\textheight, keepaspectratio]{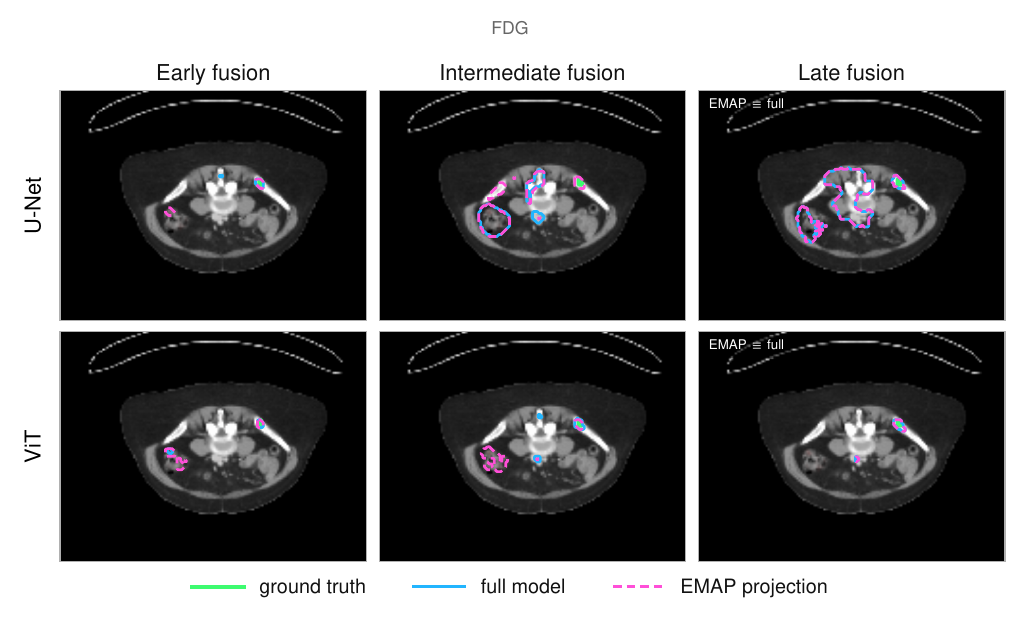}
    \vspace{2mm}

    \includegraphics[width=\linewidth, height=0.23\textheight, keepaspectratio]{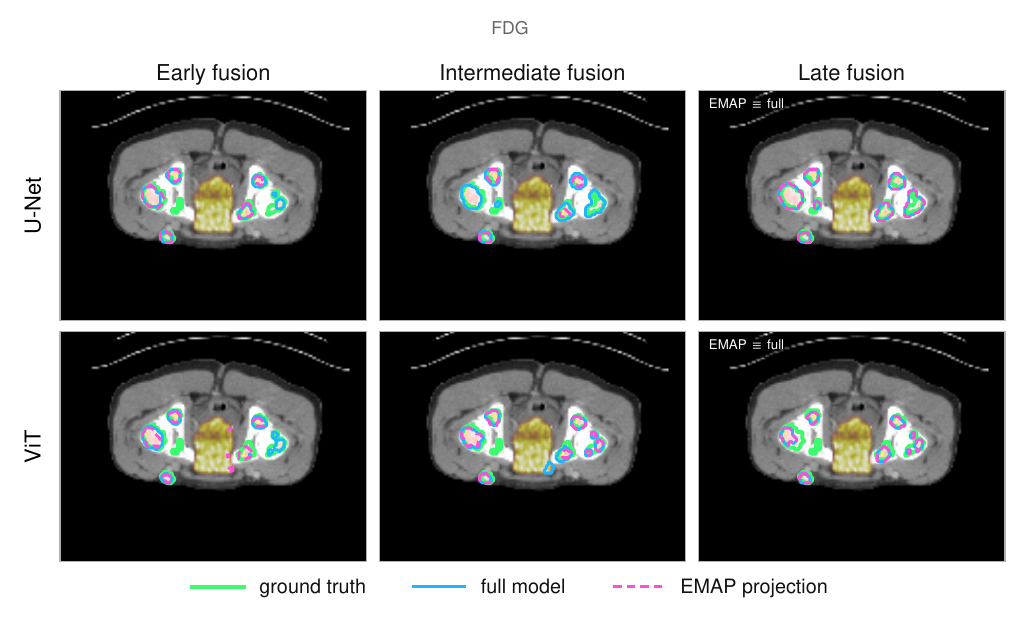}
  \end{minipage}
  \hfill
  \begin{minipage}[t]{0.48\textwidth}
    \centering
    \includegraphics[width=\linewidth, height=0.23\textheight, keepaspectratio]{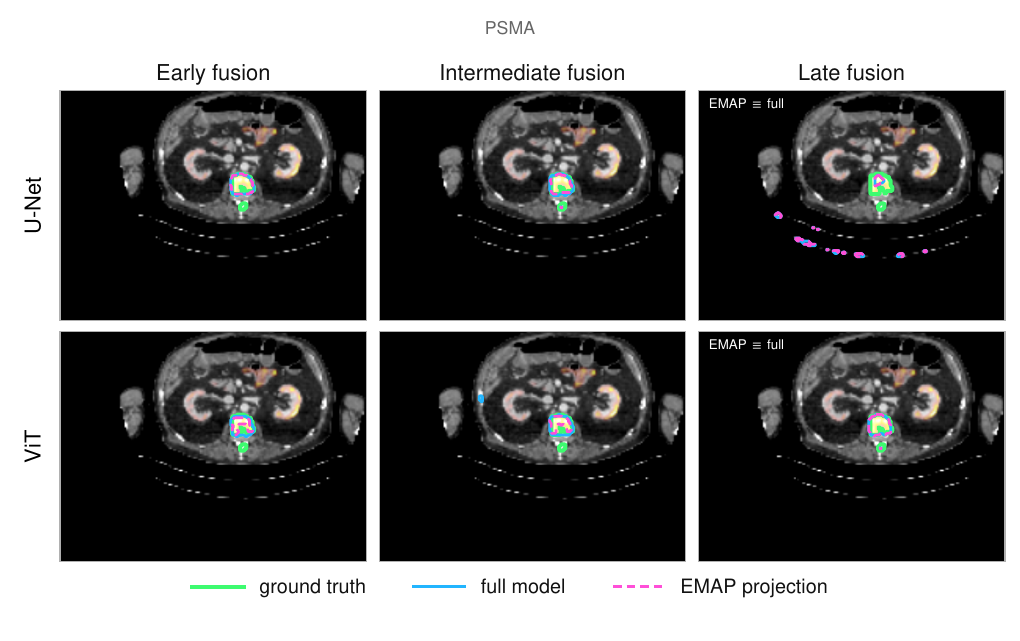}
    \vspace{2mm}

    \includegraphics[width=\linewidth, height=0.23\textheight, keepaspectratio]{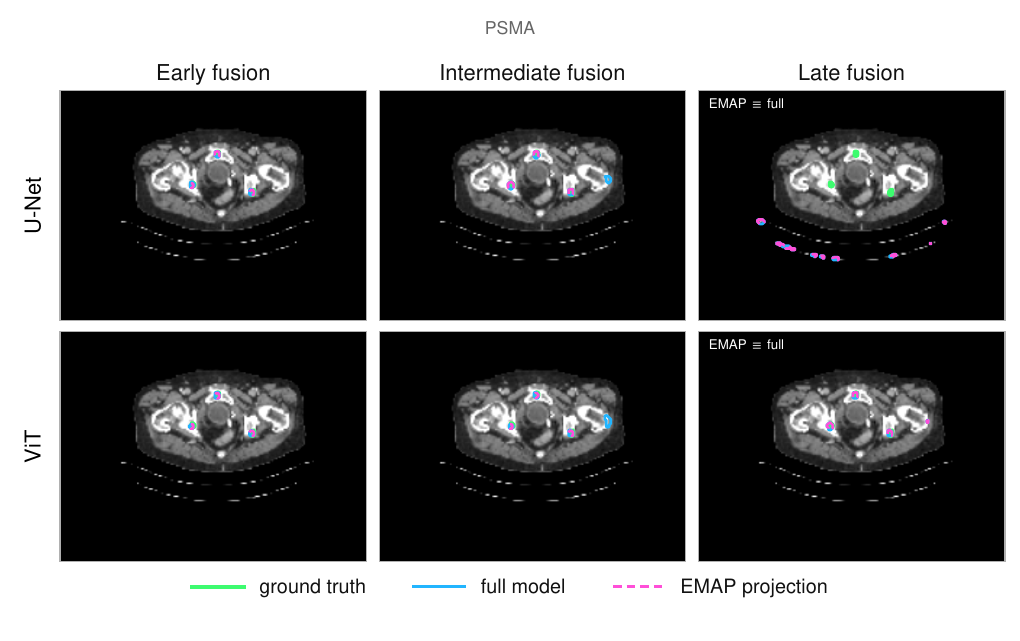}
    \vspace{2mm}

    \includegraphics[width=\linewidth, height=0.23\textheight, keepaspectratio]{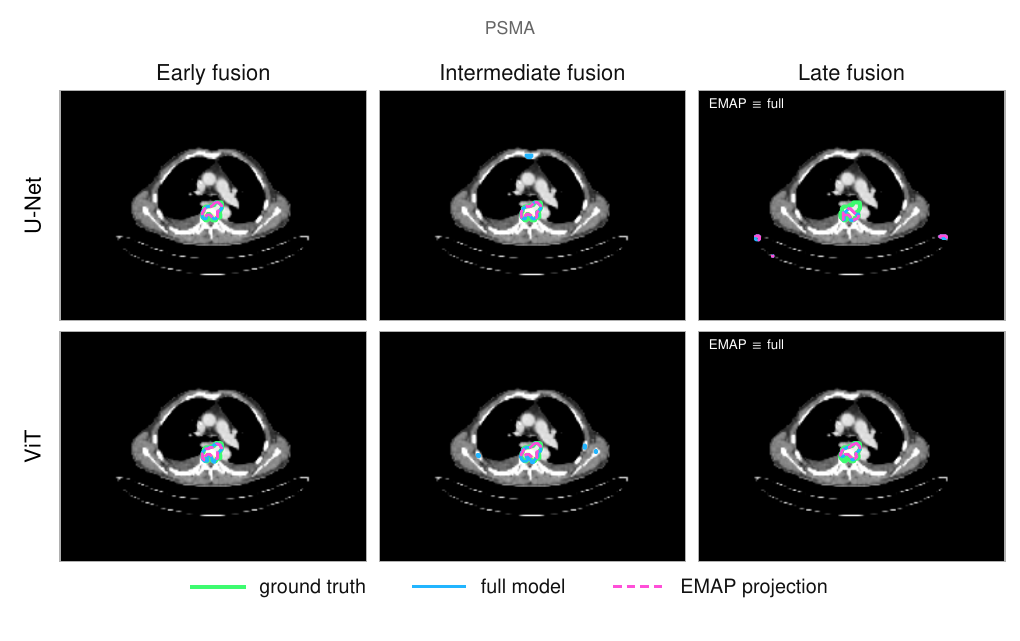}
  \end{minipage}
  \caption{Visualization of different tumor sizes on results from the autoPET challenge for FDG-PET/CT (left) and PSMA-PET/CT (right).}
  \label{fig:autopet_combined}
\end{figure*}

\begin{figure*}[t]
  \centering
  \includegraphics[
    width=\textwidth,
    height=0.28\textheight,
    keepaspectratio
  ]{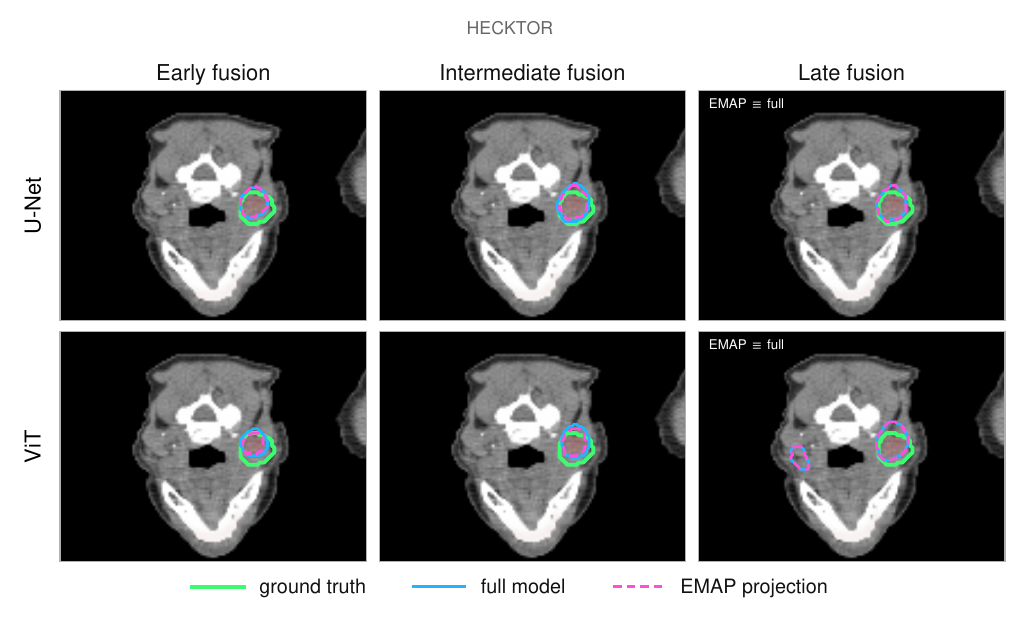}

  \vspace{2mm}

  \includegraphics[
    width=\textwidth,
    height=0.28\textheight,
    keepaspectratio
  ]{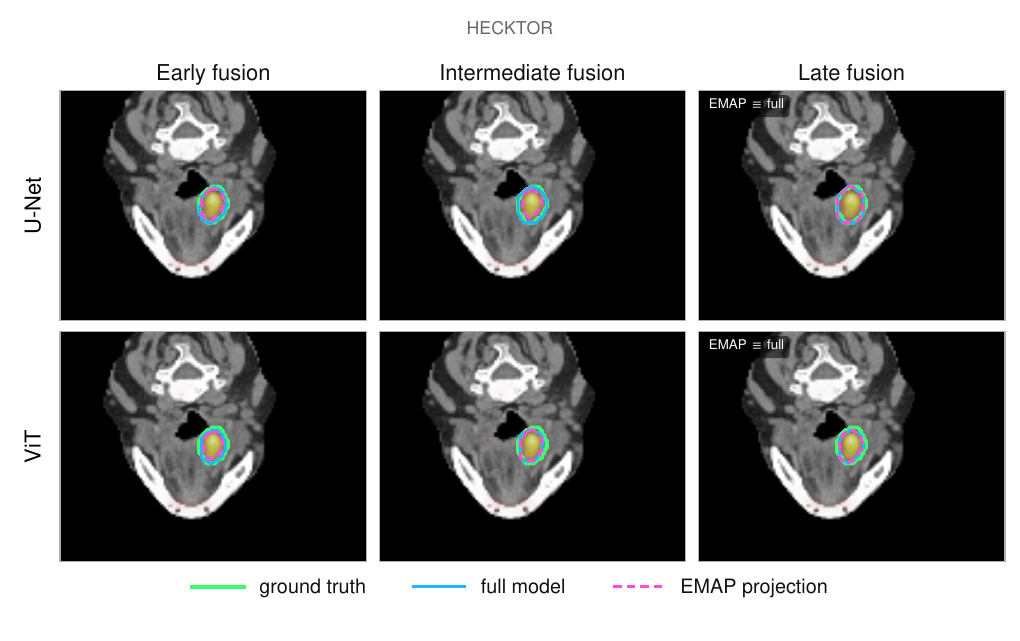}

  \vspace{2mm}
  \includegraphics[
    width=\textwidth,
    height=0.28\textheight,
    keepaspectratio
  ]{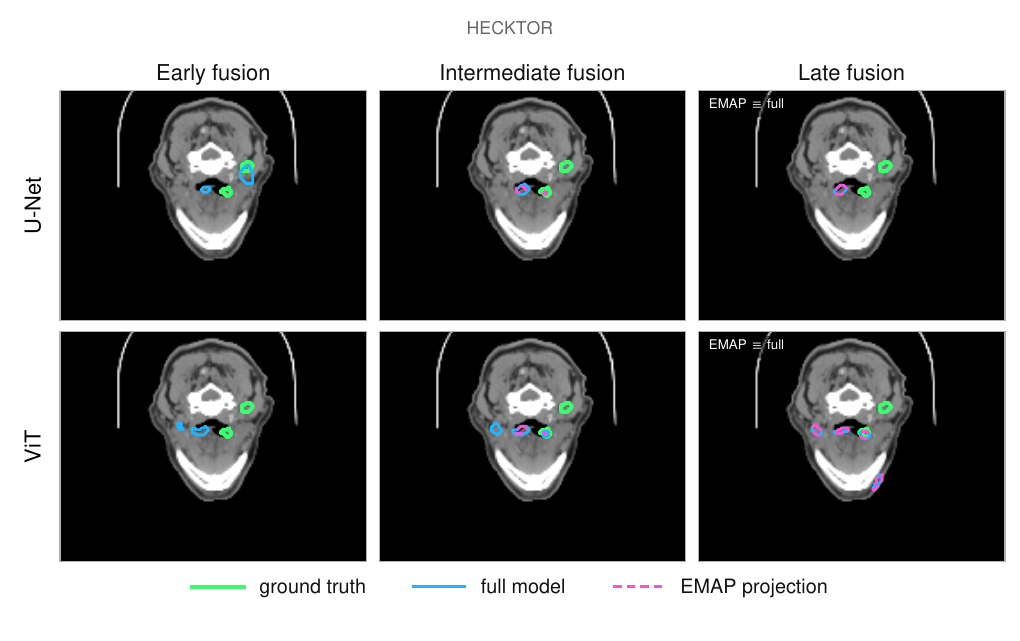}

  \caption{Visualization of different tumor sizes in HECKTOR}
  \label{fig:hecktor_combined}
\end{figure*}

\end{document}